\documentclass[conference]{IEEEtran}
\IEEEoverridecommandlockouts
\usepackage[nocompress]{cite}
\usepackage{amsmath,amssymb,amsfonts}
\usepackage{algorithmic}
\usepackage{algorithm}

\usepackage{graphicx}
\usepackage{tikz}
\usetikzlibrary{arrows.meta,decorations.pathreplacing}
\usepackage{textcomp}
\usepackage{xcolor}
\usepackage{iftex}
\ifXeTeX
  \usepackage[defaultsups]{newtxtext}
  \usepackage{newtxmath}
  \usepackage{fontspec}
  \DeclareMathAlphabet{\mathsf}{OT1}{qhv}{m}{n}
\fi
\def\BibTeX{{\rm B\kern-.05em{\sc i\kern-.025em b}\kern-.08em
    T\kern-.1667em\lower.7ex\hbox{E}\kern-.125emX}}
\begin{document}
\raggedbottom
\bstctlcite{IEEEexample:BSTcontrol}

\title{Resource-Efficient Cloud-Assisted VLA Robot Manipulation Robust Against Communication Delay%
\thanks{This work is supported in part by JST-ALCA-Next Japan Grant Number JPMJAN24F1.}%
}

\author{\IEEEauthorblockN{Shohei Kamiguchi and Takayuki Nishio}
\IEEEauthorblockA{School of Engineering, Institute of Science Tokyo, Tokyo 152-8550, Japan\\
Email: nishio@ict.eng.isct.ac.jp}
}

\maketitle

\begin{abstract}
Vision-Language-Action (VLA) models built on large vision-language models (VLMs) are difficult to run within the control period on a robot's onboard computer, and executing them on a remote server places the communication delay in the control loop and loads the server in proportion to the query rate.
This paper proposes Cloud-assisted Robot Control (CRC), in which a VLM on a remote server cooperates with a small VLA on the robot under the constraint that the robot sends an observation only once per transmission period.
The server returns a small number of latent tokens compressed from the internal representation of the VLM, and the small VLA takes them in place of the language instruction and generates actions from the latest observation; both models are trained end-to-end with simulated delays.
On LIBERO-Long with emulated network delay, CRC achieved a 91\% success rate even when the robot queried the server only once per second, higher than synchronous remote execution of $\pi_{0.5}$ at about one quarter of its server occupancy.
\end{abstract}


\section{Introduction}\label{sec:intro}

\suppressfloats[t]
\begin{figure}[t]
  \centering
  \includegraphics[width=\columnwidth]{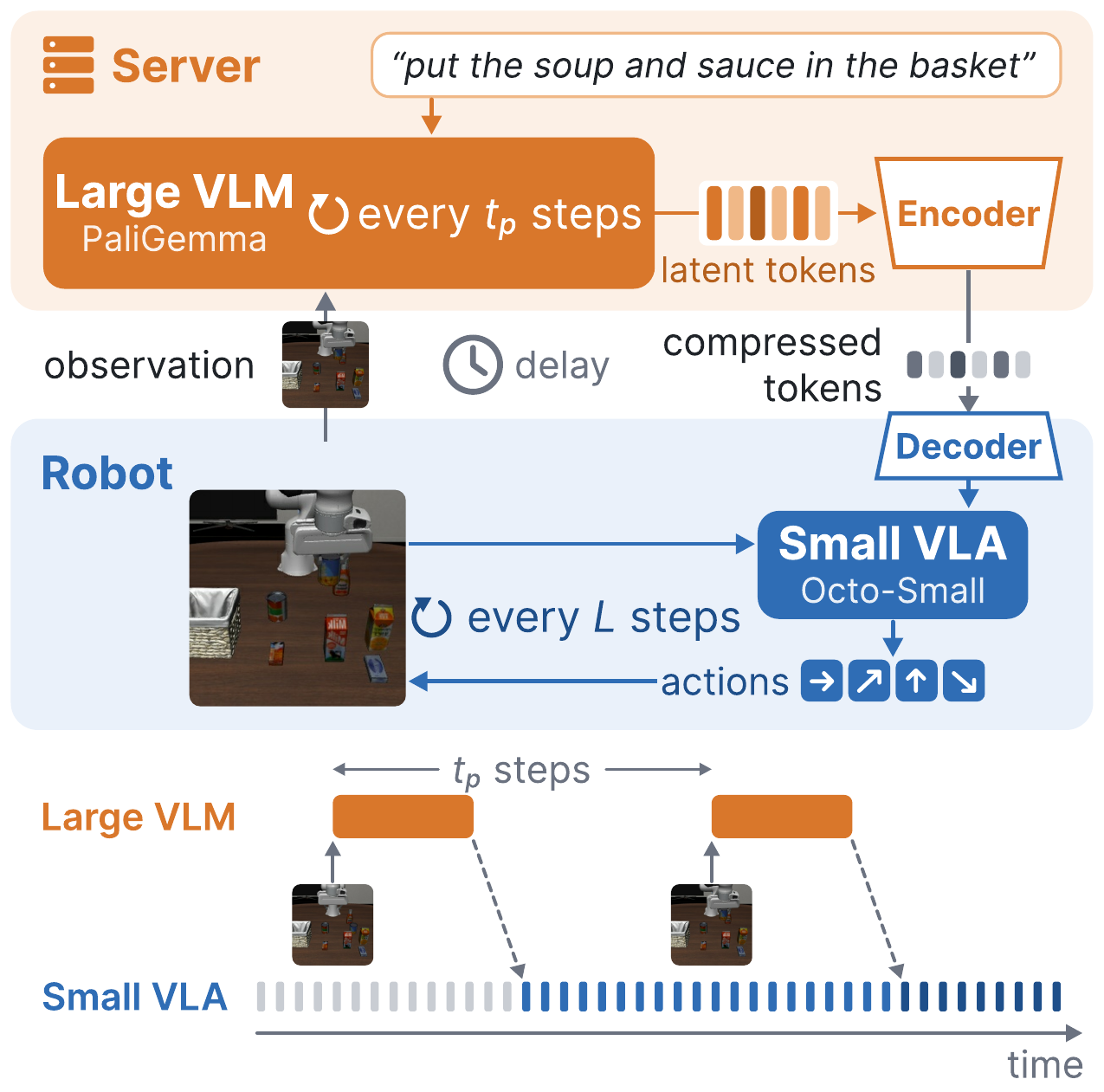}
  \caption{Architecture of CRC (top) and the timing of the two models (bottom).
    The server returns compressed latent tokens every $t_p$ steps, and the robot generates $L$ actions every $L$ steps from the latest tokens and the current image.}
  \label{fig:overview}
\end{figure}

Robots in homes and other unstructured environments must handle tasks and objects that are not fixed in advance.
Vision-Language-Action (VLA) models such as OpenVLA~\cite{kim2024openvla} and $\pi_{0.5}$~\cite{black2025pi05}, built on large vision-language models (VLMs), map camera images and a natural-language instruction directly to robot actions and have been reported to generalize to environments unseen in training.
However, their billions of parameters make it difficult to run them within the control period on the computer that a robot can carry.

Offloading the VLA to a cloud or edge server with GPUs removes this constraint, but every action update then waits for a round trip, so the communication delay and its variation directly delay the robot's response, and the server load grows with the number of robots and the query rate.
Split computing~\cite{matsubara2023split}, which offloads only part of the model, has also been applied to VLAs~\cite{majima2026splitvla}; however, the intermediate representations of VLM-based VLAs consist of many high-dimensional tokens, so a naive split can transmit more data than the input images, and reducing this traffic to the level of compressed video has not been sufficiently studied.

Alternatively, a small policy such as Octo-Small~\cite{ghosh2024octo} runs on the robot without communication.
Having no large language model and far fewer parameters, it performs well on tasks seen in training but generalizes less well than large VLAs to changes in the instruction or in the placement of objects.

We therefore consider combining a large VLA on the cloud, which is capable but costly, with a small VLA on the robot, which is limited but runs locally.
The combination is motivated by the structure of manipulation tasks: interpreting the instruction and identifying the target object require high representational capacity but change slowly, whereas moving the end effector requires fast reaction to the current observation.
Assigning the former to the server and the latter to the robot can reduce the query rate to the server and the sensitivity of control to the communication delay.

Existing work that combines a large model with a small model pursues other goals.
Speculative decoding~\cite{wang2025specvla,zheng2026kerv,zheng2026heisd} accelerates VLA inference by letting the large model verify actions drafted by a small model on the same computer.
Other studies~\cite{dong2026rtexpoft,zhu2026arli} keep the robot moving during the inference delay of a large VLA, but call the large model for every action chunk and treat the inference time as the only source of delay.
Neither line of work addresses a remote server reached over a channel with time-varying delay at a limited query rate.
To the best of our knowledge, the closest work is AsyncVLA~\cite{hirose2026asyncvla}, which targets robot navigation: a large VLA on a remote workstation returns compressed embeddings of its action tokens to an Edge Adapter on the robot, which generates multi-step actions from them and the current image, achieving navigation under delays of up to about 6\,s in a real environment.
However, its large VLA communicates at every inference at its own speed, the communication volume and the server load were not evaluated, and manipulation tasks were not examined.

This paper proposes Cloud-assisted Robot Control (CRC), in which a VLM on a remote server cooperates with a small VLA on the robot for manipulation tasks.
To limit the server load, the robot sends an observation only once every $t_p$ steps.
The VLM of $\pi_{0.5}$ on the server compresses its internal representation into a few latent tokens and returns them, and Octo-Small on the robot receives them in place of the language instruction and generates actions from the current observation (Fig.~\ref{fig:overview}).
In contrast to the dedicated Edge Adapter of AsyncVLA, this design reuses a small VLA pretrained on robot action data and its language input, so the scene understanding of the VLM is conveyed while the pretrained small VLA is preserved, and the whole system is trained end-to-end with simulated communication delays.
Evaluations on LIBERO-Long~\cite{liu2023libero} and LIBERO-PRO~\cite{zhou2025liberopro} with emulated network delay show that, even when the robot queries the server only once per second, CRC keeps a high success rate on LIBERO-Long, where periodic remote execution of the large VLA fails, with less server time and communication than remote execution.
The contributions of this paper are as follows.
\begin{itemize}
  \item A system model of cloud-assisted robot arm control that accounts for the communication delay, the transmission frequency, and the server's computational resources.
  \item An evaluation of server--robot model cooperation on manipulation tasks in terms of success rate, communication volume, and server occupancy under communication delay.
  \item CRC, which feeds compressed latent tokens of the remote VLM to the language input of the small VLA and keeps a success rate comparable to or higher than that of remote execution in most of the evaluated settings while reducing the server occupancy.
\end{itemize}

\section{System Model}\label{sec:system}

A robot with a camera and an arm and a remote server with GPUs are connected by channels with a time-varying delay and no bandwidth constraint.
The server hosts a VLM $f_{\boldsymbol{\phi}}$, a linear map $\mathbf{W}$, and an encoder $\mathrm{Enc}_{\boldsymbol{\psi}}$, whose composition $\Psi$ maps the observation and the instruction to compressed latent tokens; the robot hosts the decoder $\mathrm{Dec}_{\boldsymbol{\psi}}$ and a small VLA $g_{\boldsymbol{\theta}}$, where $\boldsymbol{\phi}$, $\mathbf{W}$, $\boldsymbol{\psi}$, and $\boldsymbol{\theta}$ are learnable.

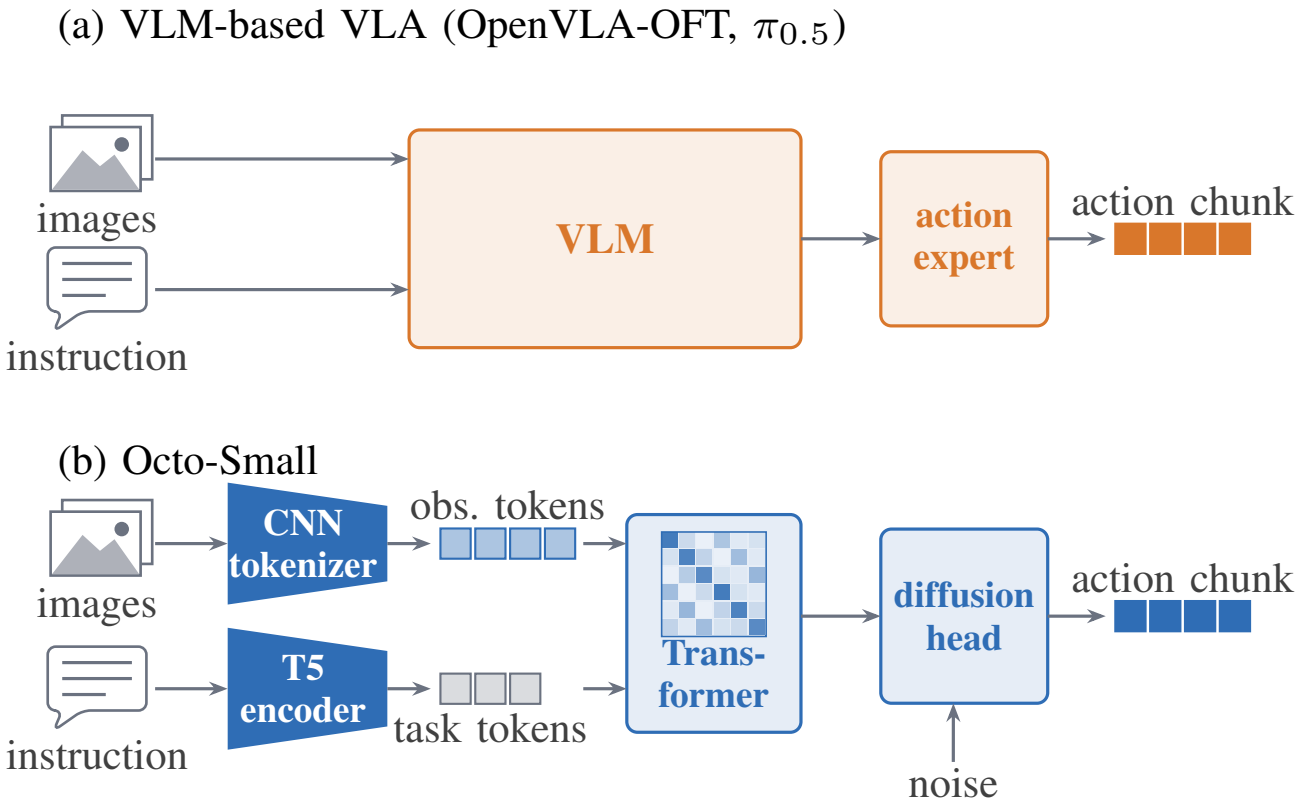
\begin{figure}[t]
  \centering
  \definecolor{archOrange}{HTML}{D9772B}
\definecolor{archBlue}{HTML}{2F6DB5}
\definecolor{archGrey}{HTML}{6B7280}
\begin{tikzpicture}[
    x=1cm, y=1cm, scale=0.96, font=\footnotesize,
    layer/.style={draw, rounded corners=2pt, line width=0.6pt},
    arr/.style={-{Stealth[length=3.5pt]}, line width=0.6pt, archGrey},
    tag/.style={font=\footnotesize, text=black!75, inner sep=1pt},
    tok/.style={draw, line width=0.4pt, minimum width=0.2cm, minimum height=0.2cm, inner sep=0pt},
  ]
  \newcommand{\imgicon}[2]{%
    \draw[draw=archGrey, fill=white, line width=0.5pt] (#1-0.24,#2-0.14) rectangle (#1+0.38,#2+0.3);
    \draw[draw=archGrey, fill=white, line width=0.5pt] (#1-0.32,#2-0.22) rectangle (#1+0.3,#2+0.22);
    \fill[archGrey!55] (#1-0.31,#2-0.21) -- (#1-0.1,#2+0.06) -- (#1+0.02,#2-0.05) -- (#1+0.12,#2+0.03) -- (#1+0.29,#2-0.21) -- cycle;
    \fill[archGrey] (#1+0.17,#2+0.1) circle (0.05);
    \node[tag, anchor=north] at (#1,#2-0.26) {images};}
  \newcommand{\txticon}[2]{%
    \draw[draw=archGrey, fill=white, line width=0.5pt, rounded corners=1.5pt]
      (#1-0.34,#2-0.2) -- (#1-0.24,#2-0.2) -- (#1-0.3,#2-0.34) -- (#1-0.1,#2-0.2) -- (#1+0.34,#2-0.2)
      -- (#1+0.34,#2+0.24) -- (#1-0.34,#2+0.24) -- cycle;
    \draw[archGrey, line width=0.6pt] (#1-0.24,#2+0.13) -- (#1+0.24,#2+0.13);
    \draw[archGrey, line width=0.6pt] (#1-0.24,#2+0.02) -- (#1+0.24,#2+0.02);
    \draw[archGrey, line width=0.6pt] (#1-0.24,#2-0.09) -- (#1+0.06,#2-0.09);
    \node[tag, anchor=north] at (#1,#2-0.36) {instruction};}
  \newcommand{\trapz}[4]{%
    \fill[#1] (#2,#3+0.42) -- (#2+1.1,#3+0.26) -- (#2+1.1,#3-0.26) -- (#2,#3-0.42) -- cycle;
    \node[text=white, font=\scriptsize\bfseries, align=center] at (#2+0.52,#3) {#4};}
  \newcommand{\attnblock}[5]{%
    \draw[layer, draw=#1, fill=#1!12] (#2,#3) rectangle (#2+#4,#3+1.5);
    \foreach \r/\row in {0/{90,25,10,40,15,20},1/{20,85,30,10,45,15},2/{10,35,80,20,15,50},3/{45,10,25,90,20,15},4/{15,50,10,30,85,25},5/{30,15,45,20,25,80}} {
      \foreach \c/\v in {0/0,1/1,2/2,3/3,4/4,5/5} {
        \pgfmathsetmacro{\shade}{{\row}[\c]}
        \fill[#1!\shade!white] (#2+#4/2-0.36+0.12*\c,#3+1.38-0.12*\r) rectangle ++(0.11,-0.11);}}
    \draw[#1, line width=0.3pt] (#2+#4/2-0.36,#3+1.38) rectangle ++(0.72,-0.72);
    \node[text=#1, font=\scriptsize\bfseries, align=center, anchor=south] at (#2+#4/2,#3+0.04) {#5};}
  \newcommand{\outblock}[5]{%
    \draw[layer, draw=#1, fill=#1!12] (#2,#3) rectangle (#2+#4,#3+1.2);
    \node[text=#1, font=\scriptsize\bfseries, align=center] at (#2+#4/2,#3+0.6) {#5};}
  \newcommand{\tokrow}[4]{\foreach \i in {1,...,#4} {\node[tok, #1] at (#2+0.24*\i-0.12,#3) {};}}

  \node[anchor=west] at (0.05,2.25) {(a) VLM-based VLA (OpenVLA-OFT, $\pi_{0.5}$)};
  \imgicon{0.45}{1.35}
  \txticon{0.45}{0.5}
  \draw[layer, draw=archOrange, fill=archOrange!12] (2.6,0.05) rectangle (5.3,1.55);
  \node[text=archOrange, font=\footnotesize\bfseries] at (3.95,0.8) {VLM};
  \draw[arr] (0.85,1.35) -- (2.6,1.35);
  \draw[arr] (0.85,0.45) -- (2.6,0.45);
  \outblock{archOrange}{5.85}{0.2}{1.15}{action\\expert}
  \draw[arr] (5.3,0.8) -- (5.85,0.8);
  \draw[arr] (7.0,0.8) -- (7.4,0.8);
  \tokrow{fill=archOrange, draw=archOrange}{7.45}{0.8}{4}
  \node[tag, anchor=south] at (7.93,0.92) {action chunk};

  \node[anchor=west] at (0.05,-0.75) {(b) Octo-Small};
  \imgicon{0.45}{-1.3}
  \txticon{0.45}{-2.25}
  \trapz{archBlue}{1.35}{-1.3}{CNN\\tokenizer}
  \trapz{archBlue}{1.35}{-2.3}{T5\\encoder}
  \draw[arr] (0.85,-1.3) -- (1.35,-1.3);
  \draw[arr] (0.85,-2.3) -- (1.35,-2.3);
  \draw[arr] (2.45,-1.3) -- (2.75,-1.3);
  \draw[arr] (2.45,-2.3) -- (2.75,-2.3);
  \tokrow{fill=archBlue!40, draw=archBlue}{2.8}{-1.3}{4}
  \node[tag, anchor=south] at (3.28,-1.18) {obs.\ tokens};
  \tokrow{fill=archGrey!25, draw=archGrey}{2.8}{-2.3}{3}
  \node[tag, anchor=north] at (3.16,-2.42) {task tokens};
  \attnblock{archBlue}{4.1}{-2.6}{1.2}{Trans-\\former}
  \draw[arr] (3.8,-1.3) -- (4.1,-1.3);
  \draw[arr] (3.8,-2.3) -- (4.1,-2.3);
  \outblock{archBlue}{5.85}{-2.4}{1.15}{diffusion\\head}
  \draw[arr] (5.3,-1.8) -- (5.85,-1.8);
  \node[tag] (bnoise) at (6.35,-2.95) {noise};
  \draw[arr] (bnoise) -- (6.35,-2.4);
  \draw[arr] (7.0,-1.8) -- (7.4,-1.8);
  \tokrow{fill=archBlue, draw=archBlue}{7.45}{-1.8}{4}
  \node[tag, anchor=south] at (7.93,-1.68) {action chunk};
\end{tikzpicture}
  \caption{Architectures of (a) a VLA built on a VLM and (b) Octo-Small.}
  \label{fig:vla}
\end{figure}

Fig.~\ref{fig:vla} shows the architectures of the two kinds of models.
$f_{\boldsymbol{\phi}}$ is the VLM of a VLA such as OpenVLA-OFT~\cite{kim2025oft} or $\pi_{0.5}$~\cite{black2025pi05}, in which an action head or expert generates an action chunk from the output of the VLM (Fig.~\ref{fig:vla}(a)), and $g_{\boldsymbol{\theta}}$ is a small VLA such as Octo-Small~\cite{ghosh2024octo}, which has no language model and feeds the instruction tokenized by a T5 encoder and the images to a small Transformer (Fig.~\ref{fig:vla}(b)).

\begin{figure}[t]
  \centering
  \definecolor{seqOrange}{HTML}{D9772B}
\definecolor{seqBlue}{HTML}{2F6DB5}
\definecolor{seqDark}{HTML}{1E4F8A}
\definecolor{seqPale}{HTML}{6E9BD8}
\definecolor{seqGrey}{HTML}{6B7280}
\definecolor{seqLight}{HTML}{C9CDD3}
\begin{tikzpicture}[
    x=1cm, y=1cm, font=\footnotesize,
    msg/.style={-{Stealth[length=4pt]}, line width=0.7pt},
    act/.style={-{Stealth[length=3pt]}, line width=0.6pt},
    obs/.style={-{Stealth[length=3pt]}, line width=0.5pt, dashed, seqGrey},
    head/.style={rounded corners=2pt, minimum width=2.1cm, minimum height=0.5cm, inner sep=1pt},
  ]
  \def\xE{1.2}  \def\xS{4.45}  \def\xL{7.45}  \def\h{0.27}
  \pgfmathsetmacro{\yend}{-0.35-\h*18.8}
  \newcommand{\yy}[1]{-0.35-\h*(#1)}

  \foreach \x in {\xE,\xS,\xL} \draw[seqLight, line width=0.6pt, dashed] (\x,0.1) -- (\x,\yend);
  \node[head, fill=seqBlue!12, draw=seqBlue!60] at (\xE,0.42) {Robot};
  \node[head, fill=seqBlue, text=white] at (\xS,0.42) {\textbf{Small VLA}};
  \node[head, fill=seqOrange, text=white] at (\xL,0.42) {\textbf{Large VLM}};

  \foreach \k/\lab in {0/{\tau_0}, 8/{\tau_1}, 16/{\tau_2}} {
    \draw[seqGrey] (\xE-0.08,{\yy{\k}}) -- (\xE+0.08,{\yy{\k}});
    \node[anchor=east, inner sep=1pt] at (\xE-0.12,{\yy{\k}}) {$\lab$};
  }
  \draw[decorate, decoration={brace, amplitude=3pt}, seqGrey]
    (0.35,{\yy{8}}) -- node[left=3pt, text=black] {$t_p$} (0.35,{\yy{0}});

  \fill[seqLight!60] (\xE-0.07,{\yy{0}}) rectangle (\xE+0.07,{\yy{3}});
  \node[anchor=west, text=seqGrey] at (\xE+0.12,{\yy{1.6}}) {hold $\mathbf{a}_{\mathrm{s}}$};

  \foreach \k/\d/\n in {0/3/0, 8/4/1} {
    \draw[msg, seqGrey] (\xE,{\yy{\k}}) -- node[pos=0.78, above=-1pt, text=black] {$o_{\tau_{\n}}$} (\xL-0.1,{\yy{\k}});
    \fill[seqOrange] (\xL-0.1,{\yy{\k}}) rectangle (\xL+0.1,{\yy{\k+\d}});
    \draw[decorate, decoration={brace, amplitude=2pt}, seqGrey]
      (\xL+0.17,{\yy{\k}}) -- node[right=2pt, text=black] {$d_{\n}$} (\xL+0.17,{\yy{\k+\d}});
    \draw[msg, seqOrange] (\xL-0.1,{\yy{\k+\d}}) -- node[pos=0.25, above=-1pt, text=black] {$\mathbf{C}_{\tau_{\n}}$} (\xS+0.1,{\yy{\k+\d}});
  }
  \draw[msg, seqGrey] (\xE,{\yy{16}}) -- node[pos=0.78, above=-1pt, text=black] {$o_{\tau_2}$} (\xL-0.1,{\yy{16}});
  \fill[seqOrange] (\xL-0.1,{\yy{16}}) rectangle (\xL+0.1,\yend);

  \foreach \k/\c in {3/seqPale, 7/seqPale, 11/seqPale, 15/seqDark} {
    \draw[obs] (\xE,{\yy{\k}}) -- (\xS-0.1,{\yy{\k}});
    \fill[\c] (\xS-0.1,{\yy{\k}+0.1}) rectangle (\xS+0.1,{\yy{\k}-0.1});
    \foreach \j in {0,...,3}
      \draw[act, \c] (\xS-0.1,{\yy{\k+\j+0.45}}) -- (\xE+0.07,{\yy{\k+\j+0.45}});
  }
  \draw[decorate, decoration={brace, amplitude=2pt}, seqGrey]
    (\xS+0.17,{\yy{3}}) -- node[right=2pt, text=black] {$L$} (\xS+0.17,{\yy{7}});
  \node[anchor=west, text=seqBlue] at (\xS+0.2,{\yy{10}}) {still uses $\mathbf{C}_{\tau_0}$};

  \begin{scope}[shift={(0,\yend-0.3)}]
    \draw[act, seqPale] (0.3,0) -- (0.75,0);
    \node[anchor=west] at (0.8,0) {action from $\mathbf{C}_{\tau_0}$};
    \draw[act, seqDark] (3.35,0) -- (3.8,0);
    \node[anchor=west] at (3.85,0) {from $\mathbf{C}_{\tau_1}$};
    \draw[obs] (5.75,0) -- (6.2,0);
    \node[anchor=west] at (6.25,0) {current obs.};
  \end{scope}
\end{tikzpicture}
  \caption{Timing of CRC at run time with $t_p=8$ and $L=4$.
    $\mathbf{C}_{\tau_1}$ arrives in the middle of a chunk and is used from the next chunk boundary.}
  \label{fig:seq}
\end{figure}
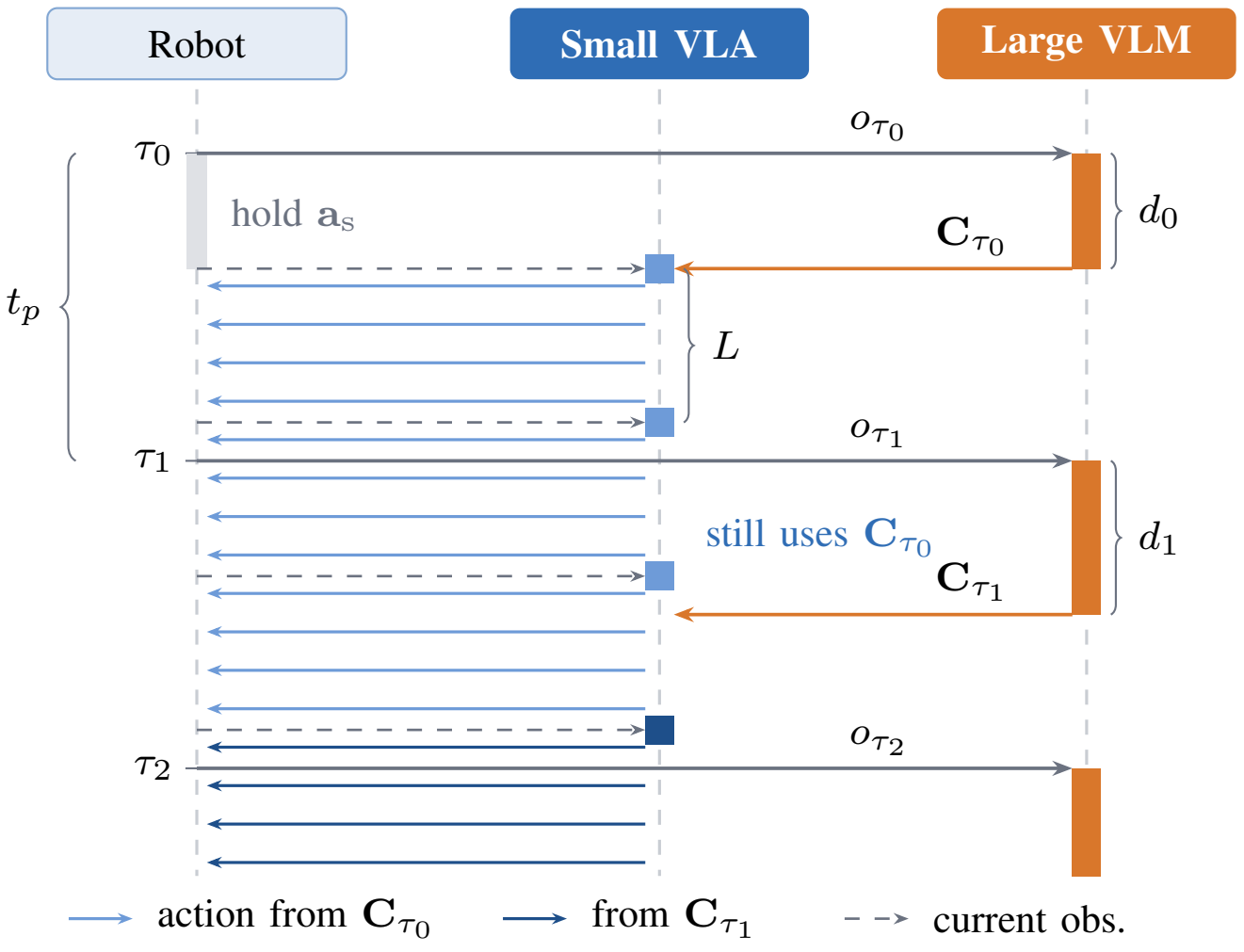

We divide time into steps whose length equals the control period $T_{\mathrm{s}}$ and index them by $t=0,1,\dots$; $o_t$ is the observation at step $t$, and $\ell$ is the instruction.
Fig.~\ref{fig:seq} shows the timing of transmission, server inference, and action generation.
Taking $t=0$ as the step at which the robot starts operating, the robot sends $o_{\tau_n}$ and $\ell$ to the server at steps $\tau_n=nt_p$ ($n=0,1,\dots$) with the transmission period $t_p$, and the server returns the compressed latent tokens $\mathbf{C}_{\tau_n}=\Psi(o_{\tau_n},\ell)\in\mathbb{R}^{K\times D_c}$, i.e., $K$ tokens of dimension $D_c$.
The uplink message size $B_{\mathrm{u}}$ is dominated by the images, and the downlink message size $B_{\mathrm{d}}$ is proportional to $KD_c$.
$\mathbf{C}_{\tau_n}$ arrive $d_n\ge1$ steps after transmission owing to the server inference time $\kappa_n$ and the round-trip time $R_n$.
The server processes only the latest observation received during inference; with $\mathcal{N}$ the set of processed indices, the latest compressed latent tokens held by the robot at $t$ were sent at
\begin{equation}
  \sigma(t)=\max\{\tau_n : n\in\mathcal{N},\ \tau_n+d_n\le t\}
  \label{eq:sigma}
\end{equation}
and their age $\Delta_t=t-\sigma(t)$ is the Age of Information~\cite{yates2021aoi}.

The server occupancy per robot over an episode of $T_{\mathrm{ep}}$ steps is
\begin{equation}
  \gamma=\frac{1}{T_{\mathrm{ep}}T_{\mathrm{s}}}\sum_{n\in\mathcal{N}}\kappa_n\approx\frac{\kappa}{t_pT_{\mathrm{s}}}
  \label{eq:occ}
\end{equation}
for a constant inference time $\kappa$, and $1/\gamma$ roughly measures the number of robots one server can serve.
The communication volume per episode is $V=B_{\mathrm{u}}N_{\mathrm{u}}+B_{\mathrm{d}}|\mathcal{N}|$ with $N_{\mathrm{u}}$ transmitted observations.

The observation $o_t$ consists of the third-person and wrist camera images, and the action $\mathbf{a}_t\in\mathbb{R}^{7}$ is the end-effector displacement and the gripper opening.
An episode succeeds if the environment reaches a goal state of $\ell$ within $T$ steps.
The robot generates $\mathbf{a}_t$ by the small VLA $g_{\boldsymbol{\theta}}$ from its observations and the compressed latent tokens received by step $t$, and the problem is to learn $g_{\boldsymbol{\theta}}$ and $\Psi$ that achieve a high success rate under a given $t_p$ and time-varying $d_n$.
Increasing $t_p$ reduces $\gamma$ and $V$ but increases $\Delta_t$, so $g_{\boldsymbol{\theta}}$ must act under a time-varying $\Delta_t$.

\section{Cloud-Assisted Robot Control (CRC)}\label{sec:method}

\subsection{Overview}\label{sec:overview}
\begin{algorithm}[t]
  \caption{Run-time procedure of CRC}
  \label{alg:runtime}
  \small
  \begin{algorithmic}[1]
    \REQUIRE Instruction $\ell$, transmission period $t_p$, chunk length $L$, stationary action $\mathbf{a}_{\mathrm{s}}$
    \item[] \textbf{Robot:}
    \STATE $\hat{\mathbf{Z}}\leftarrow\varnothing$, $\hat{\mathbf{A}}\leftarrow()$ \COMMENT{latest latent tokens, remaining actions of the current chunk}
    \FOR[terminate on success or at the step limit]{$t=0,1,\dots$}
      \STATE Acquire the observation $o_t$
      \IF{a new $(\tau,\mathbf{C}_\tau)$ has arrived}
        \STATE $\sigma\leftarrow\tau$, $\hat{\mathbf{Z}}\leftarrow\mathrm{Dec}_{\boldsymbol{\psi}}(\mathbf{C}_\tau)$ \COMMENT{$\sigma(t)$ in (\ref{eq:sigma}); (\ref{eq:codec})}
      \ENDIF
      \IF{$t\bmod t_p=0$}
        \STATE Send $(t,o_t,\ell)$ to the server and keep $o_t$
      \ENDIF
      \IF{$\hat{\mathbf{A}}$ is empty}
        \IF{$\hat{\mathbf{Z}}=\varnothing$}
          \STATE Execute $\mathbf{a}_{\mathrm{s}}$ and proceed to the next $t$ \COMMENT{waiting for the first tokens}
        \ENDIF
        \STATE $\hat{\mathbf{A}}\leftarrow(\hat{\mathbf{a}}_t,\dots,\hat{\mathbf{a}}_{t+L-1})\sim g_{\boldsymbol{\theta}}(\cdot\mid\hat{\mathbf{Z}},o_{\sigma},o_t)$ \COMMENT{(\ref{eq:edge})}
      \ENDIF
      \STATE Pop the first action of $\hat{\mathbf{A}}$ and execute it
    \ENDFOR
    \item[] \textbf{Server:}
    \LOOP
      \STATE Take the latest observation $(\tau,o_\tau,\ell)$ and discard older ones
      \STATE $\mathbf{Z}_\tau\leftarrow\mathbf{W}f_{\boldsymbol{\phi}}(o_\tau,\ell)$ \COMMENT{(\ref{eq:server})}
      \STATE $\mathbf{C}_\tau\leftarrow\mathrm{Enc}_{\boldsymbol{\psi}}(\mathbf{Z}_\tau)$ \COMMENT{(\ref{eq:codec})}
      \STATE Send $(\tau,\mathbf{C}_\tau)$ to the robot
    \ENDLOOP
  \end{algorithmic}
\end{algorithm}
Fig.~\ref{fig:overview} shows the architecture of CRC, and Algorithm~\ref{alg:runtime} shows its run-time procedure, in which the robot and the server run concurrently.
This subsection outlines the procedure, and Sections~\ref{sec:server}--\ref{sec:training} detail each component.
CRC assigns the processing that requires representational capacity but changes slowly to the server-side VLM,
and the control of the end effector that requires responsiveness to the robot-side small VLA.
The internal representation $\mathbf{H}_\tau$ of the server-side VLM is transformed by a linear map $\mathbf{W}$ into
$K$ latent tokens $\mathbf{Z}_\tau$, which are compressed by the encoder $\mathrm{Enc}_{\boldsymbol{\psi}}$ of an autoencoder and transmitted.
Octo-Small~\cite{ghosh2024octo} on the robot receives $\hat{\mathbf{Z}}_{\sigma(t)}$, decoded by the decoder $\mathrm{Dec}_{\boldsymbol{\psi}}$, in place of the language instruction,
and generates an action chunk of $L$ steps from $o_{\sigma(t)}$ and $o_t$.

Because the server sends latent tokens rather than actions, the executed actions are always generated on the robot from the current observation, and the latent tokens that arrive late are used only as an input to that generation.
Moreover, because the language input of the small VLA is reused, the knowledge of the VLM can be exploited while preserving the pretrained architecture, without adding a new fusion module.
The latent tokens are learned from the action loss.

\subsection{Server-Side VLM}\label{sec:server}
The server-side VLM is PaliGemma, the VLM of $\pi_{0.5}$~\cite{black2025pi05} trained on LIBERO, and the modules for action generation are not used.
It takes as input a sequence of length $N$ obtained by tokenizing and concatenating the images and the instruction, and outputs the hidden states of the last layer of Gemma,
\begin{equation}
  \mathbf{H}_\tau=f_{\boldsymbol{\phi}}(o_\tau,\ell)\in\mathbb{R}^{N\times D}
  \label{eq:server}
\end{equation}
where $D$ is the hidden dimension.
The weights of the VLM are frozen, and only the parameters $\boldsymbol{\phi}$ of the LoRA added to Gemma are trained.

\subsection{Latent Token Compression and Transmission}\label{sec:latent}
A learnable linear map $\mathbf{W}\in\mathbb{R}^{K\times N}$ reduces $\mathbf{H}_\tau$ to $K$ latent tokens, the number of language tokens of Octo-Small, and an autoencoder compresses each token from $D$ to $D_c$ dimensions for the downlink:
\begin{equation}
  \mathbf{Z}_\tau=\mathbf{W}\mathbf{H}_\tau,\qquad
  \mathbf{C}_\tau=\mathrm{Enc}_{\boldsymbol{\psi}}(\mathbf{Z}_\tau),\qquad
  \hat{\mathbf{Z}}_\tau=\mathrm{Dec}_{\boldsymbol{\psi}}(\mathbf{C}_\tau)
  \label{eq:codec}
\end{equation}
where $\mathbf{Z}_\tau,\hat{\mathbf{Z}}_\tau\in\mathbb{R}^{K\times D}$, $\mathbf{C}_\tau\in\mathbb{R}^{K\times D_c}$, and $\mathrm{Enc}_{\boldsymbol{\psi}}$ on the server and $\mathrm{Dec}_{\boldsymbol{\psi}}$ on the robot are one-hidden-layer MLPs with parameters $\boldsymbol{\psi}$ applied to each row.
Only $\mathbf{C}_\tau$ is sent, so $B_{\mathrm{d}}$ is $D_c/D$ of that of sending $\mathbf{Z}_\tau$, and $\Psi$ is $\mathrm{Enc}_{\boldsymbol{\psi}}\circ\mathbf{W}\circ f_{\boldsymbol{\phi}}$.
The observation $o_{\sigma(t)}$ that the robot-side small VLA also takes is kept on the robot and not sent back.

\subsection{Robot-Side Small VLA}\label{sec:edge}
The robot-side small VLA $g_{\boldsymbol{\theta}}$ is Octo-Small~\cite{ghosh2024octo}, a diffusion policy pretrained on the Open X-Embodiment data, with $\hat{\mathbf{Z}}_{\sigma(t)}$ fed to the linear layer that originally projects the T5 instruction tokens.
Only this layer is newly initialized with input dimension $D$; the other weights start from the pretrained values, and the task is given only through the latent tokens.

With $o_{\sigma(t)}$ and $o_t$ in the observation window of length 2, the small VLA samples an action chunk of length $L$ from its diffusion action head,
\begin{equation}
  \hat{\mathbf{A}}_t=(\hat{\mathbf{a}}_t,\dots,\hat{\mathbf{a}}_{t+L-1})
  \sim g_{\boldsymbol{\theta}}\bigl(\cdot\mid\hat{\mathbf{Z}}_{\sigma(t)},\,o_{\sigma(t)},\,o_t\bigr)
  \label{eq:edge}
\end{equation}
where $\boldsymbol{\theta}$ denotes the parameters of the robot-side small VLA.

The robot executes the generated chunks as follows.
Let $t_{\mathrm{f}}=\tau_0+d_0=d_0$ be the step at which the first latent tokens arrive, and $t_m=t_{\mathrm{f}}+mL$ ($m=0,1,\dots$) the chunk boundaries.
The boundaries are not synchronized with the transmission steps $\tau_n$.
The action executed at step $t$ is
\begin{equation}
  \mathbf{a}_t=
  \begin{cases}
    \mathbf{a}_{\mathrm{s}}, & t<t_{\mathrm{f}},\\
    \hat{\mathbf{a}}_t\in\hat{\mathbf{A}}_{t_m}, & t_m\le t<t_m+L,
  \end{cases}
  \label{eq:policy}
\end{equation}
where $\mathbf{a}_{\mathrm{s}}$ is the stationary action, i.e., zero end-effector displacement with the gripper commanded open, and $\hat{\mathbf{A}}_{t_m}$ is the action chunk sampled by (\ref{eq:edge}) at $t=t_m$.
Because $\sigma(t)$ is read only at the boundaries, tokens that arrive during a chunk are used from the next boundary, i.e., the tokens sent at $\tau_n$ are first used at the earliest $t_m\ge\tau_n+d_n$ (e.g., $\mathbf{C}_{\tau_1}$ in Fig.~\ref{fig:seq}), and the action at $t$ depends on tokens of age $\Delta_{t_m}+(t-t_m)$.

\subsection{Training with Simulated Delays}\label{sec:training}
$\boldsymbol{\phi}$, $\mathbf{W}$, $\boldsymbol{\psi}$, and $\boldsymbol{\theta}$ are trained jointly by imitation learning on demonstration data with simulated delays, where $\boldsymbol{\theta}$ comprises all parameters of Octo-Small except the T5 encoder.
The demonstration dataset $\mathcal{D}=\{(\ell^{(e)},\{(o^{(e)}_t,\bar{\mathbf{a}}^{(e)}_t)\}_{t=0}^{T_e-1})\}_{e=1}^{E}$ consists of $E$ episodes, each with an instruction, the observations, and the demonstrated actions over $T_e$ steps; we omit the superscript $(e)$ below, and $\bar{\mathbf{A}}_t=(\bar{\mathbf{a}}_t,\dots,\bar{\mathbf{a}}_{t+L-1})$ denotes the demonstrated action chunk starting at step $t$.
Unlike the two-stage training of AsyncVLA~\cite{hirose2026asyncvla}, the whole system is trained in a single stage without sample weighting, because the robot-side small VLA starts from pretrained weights.

At run time, the robot-side small VLA generates actions at step $t$ from latent tokens computed on the observation of an earlier step $\sigma(t)=t-\Delta_t$.
If the small VLA were trained only with tokens computed on the current observation, it would face stale tokens for the first time at run time.
Each training sample therefore reproduces this situation: the latent tokens are computed on an earlier observation, and the small VLA learns to generate the actions for the current step from these stale tokens and the current observation.
Because the distribution of $\Delta_t$ depends on $t_p$ and the delay and is unknown at training time, we draw a variety of ages.
Specifically, for each pair of an episode in $\mathcal{D}$ and a step $t$ in it, we draw an age $\Delta\in\{1,\dots,\Delta_{\max}\}$ from
\begin{equation}
  p(\Delta)\propto
  \begin{cases}
    1, & 1\le\Delta\le\Delta_{\mathrm{c}},\\
    \bigl(1+(\Delta-\Delta_{\mathrm{c}})^{4}\bigr)^{-1/2}, & \Delta_{\mathrm{c}}<\Delta\le\Delta_{\max}
  \end{cases}
  \label{eq:delay}
\end{equation}
and setting $t'=\max(0,t-\Delta)$.
The server-side VLM and the autoencoder compute $\hat{\mathbf{Z}}_{t'}$ from $o_{t'}$ and $\ell$ by (\ref{eq:server}) and (\ref{eq:codec}), and the robot-side small VLA is given $\hat{\mathbf{Z}}_{t'}$ and $(o_{t'},o_t)$, i.e., the input of (\ref{eq:edge}) with $\sigma(t)=t'$.
The teachers are the demonstrated action chunks $\bar{\mathbf{A}}_{t'}$ and $\bar{\mathbf{A}}_t$, normalized per dimension; the output of $\pi_{0.5}$ is not distilled.
There are two teachers because the action head of Octo predicts one chunk for each frame of the input window under causal attention: the chunk for $o_{t'}$, which depends only on $\hat{\mathbf{Z}}_{t'}$ and $o_{t'}$, is trained toward $\bar{\mathbf{A}}_{t'}$, the chunk for $o_t$ is trained toward $\bar{\mathbf{A}}_t$, and only the latter is generated at run time by (\ref{eq:edge}).

The loss is $\mathcal{L}=\mathcal{L}_{\mathrm{act}}+\lambda\mathcal{L}_{\mathrm{rec}}$, where $\mathcal{L}_{\mathrm{act}}$ is the noise prediction error of the diffusion action head of Octo~\cite{ghosh2024octo} for both teachers, and
\begin{equation}
  \mathcal{L}_{\mathrm{rec}}
  =\frac{\mathbb{E}\bigl[\|\hat{\mathbf{Z}}_{t'}-\operatorname{sg}(\mathbf{Z}_{t'})\|_{\mathrm{F}}^2\bigr]}
        {\mathbb{E}\bigl[\|\operatorname{sg}(\mathbf{Z}_{t'})\|_{\mathrm{F}}^2\bigr]}
  \label{eq:rec}
\end{equation}
is the reconstruction error of the autoencoder with the stop-gradient operator $\operatorname{sg}(\cdot)$.
Because $\hat{\mathbf{Z}}_{t'}$ depends on $\boldsymbol{\psi}$, $\mathbf{W}$, and $\boldsymbol{\phi}$, the gradient of $\mathcal{L}_{\mathrm{act}}$ propagates to all parameters, whereas $\mathcal{L}_{\mathrm{rec}}$ updates only $\boldsymbol{\psi}$; the representation $\mathbf{Z}_{t'}$ is thus learned only through $\mathcal{L}_{\mathrm{act}}$.

\section{Evaluation Under Network Delay}\label{sec:results}

\subsection{Experimental Setup}\label{sec:setup}
\subsubsection{Tasks}\label{sec:tasks}
We use LIBERO-Long~\cite{liu2023libero}, 10 long-horizon multi-stage tasks such as putting two objects in a basket, executed from the initial states defined by the benchmark with the same tasks as in training.
To evaluate generalization beyond the training tasks, we also use three perturbations from LIBERO-PRO~\cite{zhou2025liberopro} that do not appear in training: Object (object appearance), Semantic (paraphrased instruction), and Task (changed target object or goal).
Position (initial object positions) is excluded because all methods had too low success rates for comparison.

\subsubsection{Baselines}\label{sec:baselines}
\textit{$\pi_{0.5}$}: Two baselines that execute the whole large VLA $\pi_{0.5}$~\cite{black2025pi05} on the remote server, differing in when an observation is sent: the periodic variant sends only at the steps $\tau_n=nt_p$, and the synchronous variant sends whenever its action chunk runs out and waits for the response.
Both follow the LIBERO evaluation example in openpi and execute at most 5 actions of each 10-step response before replanning.
The periodic variant skips the actions that elapsed during the round trip, executes the rest, and stays stationary for the remaining steps of the period when $t_p>5$.
The synchronous variant sends an observation after executing 5 actions and stays stationary until the response arrives.

\textit{Octo-Small}: Octo-Small~\cite{ghosh2024octo} fine-tuned on the LIBERO-Long demonstrations with its original language input and executed only on the robot, with the same number of training samples (3.2 million) as CRC.
It generates 4 actions from two consecutive observations and replans after executing them.

\textit{AsyncVLA}: A reimplementation of AsyncVLA~\cite{hirose2026asyncvla} for manipulation tasks.
The server runs $\pi_{0.5}$ and returns the last-layer features of the action expert at the final denoising step.
The Edge Adapter on the robot, an EfficientNet-B0 and a 4-layer Transformer without pretraining on robot action data, predicts 8 actions at every step from the latest features, the current and transmitted images, and the proprioceptive state, and executes the first one.
Training is in two stages of 32 epochs each with the same delay distribution (\ref{eq:delay}), data, and batch size as CRC.

\subsubsection{Implementation}\label{sec:impl}
\begin{table}[t]
  \caption{Implementation and training settings of CRC}
  \label{tab:setup}
  \centering
  \footnotesize
  \begin{tabular}{@{}l@{\hspace{0.6em}}p{0.68\columnwidth}@{}}
    \hline
    Server-side VLM & SigLIP So400m/14 and Gemma-2B ($D=2048$, 18 layers), LoRA of rank 16 on Gemma \\
    Latent tokens & $K=16$. Autoencoder $2048\to256\to D_{\mathrm{c}}=20$ (GELU) and its mirror \\
    Robot-side small VLA & Octo-Small 1.5, $L=4$ \\
    Training data & 50 demonstrations for each of the 10 tasks, replayed after removing no-op actions as in OpenVLA~\cite{kim2024openvla} \\
    Optimization & AdamW (weight decay $10^{-4}$), learning rate $10^{-4}$ ($\mathbf{W}$, $\boldsymbol{\psi}$, $\boldsymbol{\theta}$) and $5\times10^{-5}$ ($\boldsymbol{\phi}$), cosine decay after 500 warmup updates, gradient-norm clipping at 1.0 \\
    Batch and epochs & 256, 32 epochs, seed 0, $\lambda=1$, $\Delta_{\mathrm{c}}=6$, $\Delta_{\max}=20$ \\
    \hline
  \end{tabular}
\end{table}
Table~\ref{tab:setup} lists the implementation and training settings of CRC.
CRC was trained on a single machine with four NVIDIA RTX PRO 6000 Blackwell Max-Q GPUs using data parallelism over the four GPUs, and the parameters at the final epoch were evaluated.
Evaluation was performed on NVIDIA H100 GPUs of TSUBAME4.0, with the robot and the server running as separate processes on separate GPUs, connected by a channel that holds only the latest message.
The simulator is stepped in real time at 20\,Hz ($T_{\mathrm{s}}=50$\,ms per step), so the server inference time $\kappa_n$ is counted in $d_n$ as the number of steps that elapse during inference.

\subsubsection{Network Delay Model}\label{sec:delay}
Following a measurement study~\cite{alves2017rtt} that approximated the body of Internet round-trip times with a gamma distribution and the tail with a power law, we sample, for each inference result, a round-trip time
\begin{equation}
  \begin{aligned}
    R&=\min\{100\,\mathrm{ms}+X,\ R_{\max}\},\\
    X&\sim\eta\,\mathrm{Gamma}(a,b)+(1-\eta)\,\mathrm{Pareto}(c,\beta)
  \end{aligned}
  \label{eq:rtt}
\end{equation}
where the gamma distribution has shape $a$ and scale $b$ and the Pareto distribution has minimum $c$ and shape $\beta$, and the result arrives $\mathrm{round}(R/T_{\mathrm{s}})$ steps later.
$(\eta,a,b,c,\beta,R_{\max})$ is $(0.94, 2.2, 18\,\mathrm{ms}, 80\,\mathrm{ms}, 2.1, 1\,\mathrm{s})$ for Uncongested and $(0.88, 2.0, 25\,\mathrm{ms}, 120\,\mathrm{ms}, 1.7, 2\,\mathrm{s})$ for Congested, giving a mean and 99th percentile of $R$ of 146 and 291\,ms and of 176 and 618\,ms, respectively.
We also evaluate No network delay ($R=0$), in which only the server inference delays the tokens.
Bandwidth is not simulated, and all methods share the same delay sequence for each trial index.

\subsubsection{Evaluation Protocol}\label{sec:protocol}
For each combination of $t_p\in\{4,8,\dots,32\}$ and delay condition, we run one trial from each of the 10 initial states of each task, 100 episodes in total.
$T$ is 700 for LIBERO-Long and 600 for LIBERO-PRO.
The stationary period while waiting for the first tokens is counted toward $T$.

\subsection{Task Success Rate}\label{sec:success}
\begin{figure}[t]
  \centering
  \includegraphics[width=\columnwidth,trim=0 8 0 11,clip]{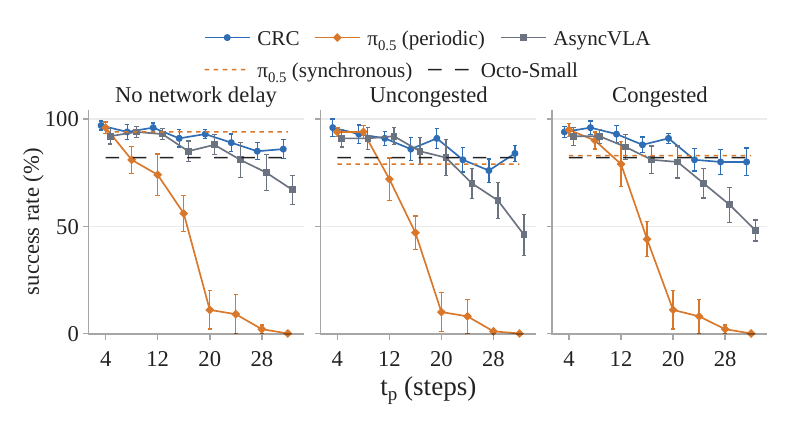}
  \caption{Success rate versus transmission period $t_p$ on LIBERO-Long.
    Each point is the success rate over 100 episodes, and the error bars are the standard error across tasks.
    The horizontal lines represent the synchronous $\pi_{0.5}$ and Octo-Small, which have no $t_p$.}
  \label{fig:sr_libero}
\end{figure}
\begin{figure}[t]
  \centering
  \includegraphics[width=\columnwidth,trim=0 8 0 7,clip]{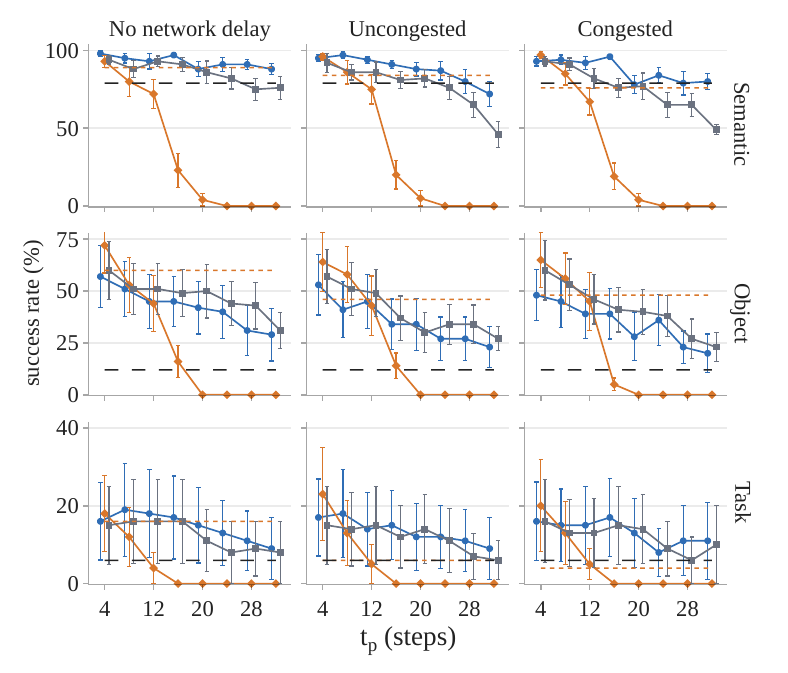}
  \caption{Success rate versus transmission period $t_p$ on the Semantic, Object, and Task perturbations of LIBERO-PRO.
    The legend and error bars are the same as in Fig.~\ref{fig:sr_libero}.}
  \label{fig:sr_pro}
\end{figure}
Figs.~\ref{fig:sr_libero} and \ref{fig:sr_pro} show the success rate.
Because CRC generates every action on the robot from the latest observation, it tolerates long transmission periods.
On LIBERO-Long, CRC keeps 76\% or higher for all $t_p$ and delay conditions, whereas the periodic $\pi_{0.5}$ falls to 11\% or lower for $t_p\ge20$, where its 5 actions per period (Section~\ref{sec:baselines}) cover only $5T/t_p$ of the $T$ steps.

At long transmission periods, the latent tokens of the VLM raise the success rate above both the small VLA alone and remote execution of the large VLA.
At $t_p=20$ under Uncongested and Congested, CRC achieves 91\%, compared with 82\% for Octo-Small alone and 79 and 83\% for the synchronous $\pi_{0.5}$, and exceeds AsyncVLA by 9--11 points.
The margin over AsyncVLA widens with $t_p$ beyond 24, from 11 points at $t_p=24$ to 32 and 38 points at $t_p=32$ under Congested and Uncongested, which suggests that reusing a small VLA pretrained on robot action data makes the robot-side model more robust to stale tokens than the Edge Adapter, which is not pretrained on robot action data.

The generalization of CRC is bounded by the robot-side small VLA.
On Semantic, CRC (72--98\%) is comparable to or higher than the other methods, but on Object all methods are low and AsyncVLA is at or above CRC in 23 of 24 conditions; Octo-Small alone drops from 82\% on LIBERO-Long to 12\% on Object, which suggests that the latent tokens extracted from the large VLA cannot fully compensate for a large performance drop of the robot-side small VLA.
\subsection{Server Occupancy}\label{sec:occupancy}
\begin{figure}[t]
  \centering
  \includegraphics[width=\columnwidth,trim=0 5 0 11,clip]{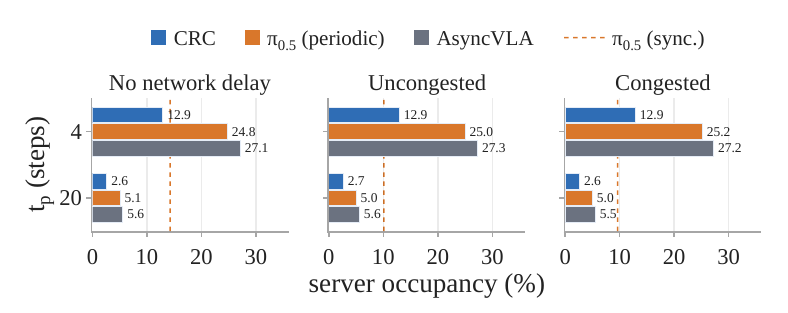}
  \caption{Server occupancy per robot on LIBERO-Long.
    The value is the total time the server spent on inference divided by the total wall-clock time of the episodes.
    The dotted line shows the synchronous $\pi_{0.5}$, which has no transmission period.}
  \label{fig:occupancy}
\end{figure}
Fig.~\ref{fig:occupancy} shows the server occupancy $\gamma$ in (\ref{eq:occ}) on LIBERO-Long.
CRC halves the server time per query because the server runs a single forward pass of the VLM without the denoising of the action expert: the average inference time per call on the H100 is 26--27\,ms for CRC, 51--52\,ms for $\pi_{0.5}$, and 56--57\,ms for AsyncVLA.
Consequently, at the same $t_p$, the occupancy of CRC is about half that of the periodic $\pi_{0.5}$ and AsyncVLA (2.6--2.7\% versus 5.0--5.6\% at $t_p=20$), so one server can serve about twice as many robots.
The occupancy of CRC depends only on $t_p$ and is almost the same under all delay conditions, whereas that of the synchronous $\pi_{0.5}$ varies with the delay, from about 14\% without network delay to about 10\% under delay, because each cycle includes waiting for the response.
Even so, under Uncongested, CRC at $t_p=20$ uses about one quarter of the server time of the synchronous $\pi_{0.5}$.
\subsection{Communication Volume}\label{sec:comm}
\begin{table}[t]
  \caption{Communication volume per message and per episode on LIBERO-Long under Uncongested, uplink images in lossless JPEG 2000 (kB)}
  \label{tab:comm}
  \centering
  \footnotesize
  \setlength{\tabcolsep}{4pt}
  \begin{tabular}{@{}llrrrr@{}}
    \hline
    & & \multicolumn{2}{c}{Per message} & \multicolumn{2}{c}{Per episode} \\
    Method & $t_p$ & Up & Down & Up & Down \\
    \hline
    \textbf{CRC} & \textbf{4} & \textbf{132} & \textbf{1.34} & \textbf{8{,}735} & \textbf{88.3} \\
    \textbf{CRC} & \textbf{20} & \textbf{132} & \textbf{1.34} & \textbf{2{,}048} & \textbf{20.7} \\
    AsyncVLA & 4 & 132 & 20.5 & 9{,}934 & 1{,}544 \\
    AsyncVLA & 20 & 132 & 20.5 & 2{,}461 & 382 \\
    $\pi_{0.5}$ (periodic) & 4 & 98.6 & 0.61 & 7{,}075 & 44.0 \\
    $\pi_{0.5}$ (periodic) & 20 & 98.6 & 0.61 & 3{,}377 & 21.0 \\
    $\pi_{0.5}$ (synchronous) & -- & 98.6 & 0.61 & 5{,}066 & 31.5 \\
    \hline
  \end{tabular}
\end{table}
Table~\ref{tab:comm} lists the uplink and downlink volumes per message and per episode ($V$ in Section~\ref{sec:system}) on LIBERO-Long under Uncongested, serialized in the msgpack format of openpi without headers; the uplink carries two lossless JPEG 2000 images, which a lossy still-image or video codec can compress further, and the instruction.
The compression of the latent tokens to about 1/100 ($D_c/D=20/2048$) makes the downlink negligible: 1.34\,kB per message for CRC, 1/98 of sending $\mathbf{Z}_\tau$ as is and 1/15 of the $10\times1024$ features of AsyncVLA, against 132\,kB of uplink images.
The traffic of CRC is therefore determined by the number of uplink messages, i.e., by $t_p$.
At $t_p=20$, CRC requires 27\% less traffic per episode than AsyncVLA and 59\% less than the synchronous $\pi_{0.5}$, while achieving a success rate comparable to or higher than both.

\section{Conclusion}\label{sec:conclusion}
This paper addressed cloud-assisted robot manipulation in which a robot queries a remote server at a limited rate over a channel with time-varying delay, and proposed CRC, in which a VLM on the server returns a small number of compressed latent tokens every $t_p$ steps and a small VLA on the robot takes them as its language input and generates actions from the latest observation.
On LIBERO-Long with emulated network delay, CRC kept a high success rate even when the robot queried the server only once per second, where periodic remote execution of the large VLA failed, with less server occupancy and communication than remote execution.
Future work includes a server shared by multiple robots and validation on a physical robot.

\section*{Acknowledgment}
This study was carried out using the TSUBAME4.0 supercomputer at Institute of Science Tokyo.

\bibliographystyle{IEEEtran}
\bibliography{refs}

@IEEEtranBSTCTL{IEEEexample:BSTcontrol,
  CTLuse_forced_etal       = "yes",
  CTLmax_names_forced_etal = "2",
  CTLnames_show_etal       = "1",
  CTLdash_repeated_names   = "no"
}

@inproceedings{kim2024openvla,
  author    = {Moo Jin Kim and others},
  title     = {{OpenVLA}: An open-source vision-language-action model},
  booktitle = {Proc. CoRL},
  year      = {2024},
  pages     = {2679--2713}
}

@inproceedings{kim2025oft,
  author    = {Moo Jin Kim and Chelsea Finn and Percy Liang},
  title     = {Fine-tuning vision-language-action models: Optimizing speed and success},
  booktitle = {Proc. RSS},
  year      = {2025}
}

@inproceedings{black2025pi05,
  author    = {Kevin Black and others},
  title     = {$\pi_{0.5}$: A vision-language-action model with open-world generalization},
  booktitle = {Proc. CoRL},
  year      = {2025},
  pages     = {17--40}
}

@inproceedings{ghosh2024octo,
  author    = {Dibya Ghosh and others},
  title     = {{Octo}: An open-source generalist robot policy},
  booktitle = {Proc. RSS},
  year      = {2024}
}

@inproceedings{liu2023libero,
  author    = {Bo Liu and others},
  title     = {{LIBERO}: Benchmarking knowledge transfer for lifelong robot learning},
  booktitle = {Proc. NeurIPS},
  year      = {2023},
  pages     = {44776--44791}
}

@misc{zhou2025liberopro,
  author = {Xueyang Zhou and others},
  title  = {{LIBERO-PRO}: Towards robust and fair evaluation of vision-language-action models beyond memorization},
  year   = {2025},
  note   = {arXiv:2510.03827}
}

@inproceedings{wang2025specvla,
  author    = {Songsheng Wang and others},
  title     = {{Spec-VLA}: Speculative decoding for vision-language-action models with relaxed acceptance},
  booktitle = {Proc. EMNLP},
  year      = {2025},
  pages     = {26928--26940}
}

@inproceedings{zheng2026kerv,
  author    = {Zihao Zheng and others},
  title     = {{KERV}: Kinematic-rectified speculative decoding for embodied {VLA} models},
  booktitle = {Proc. DAC},
  year      = {2026}
}

@misc{zheng2026heisd,
  author = {Zihao Zheng and others},
  title  = {{HeiSD}: Hybrid speculative decoding for embodied vision-language-action models with kinematic awareness},
  year   = {2026},
  note   = {arXiv:2603.17573}
}

@misc{zhu2026arli,
  author = {Brian Zhu and others},
  title  = {Learning to act while waiting: {RL} finetuning of generalist robot policies under inference latency},
  year   = {2026},
  note   = {arXiv:2608.23831}
}

@misc{dong2026rtexpoft,
  author = {Perry Dong and Kuo-Han Hung and Dorsa Sadigh and Chelsea Finn},
  title  = {Reinforcement learning for real-time vision-language-action policies},
  year   = {2026},
  note   = {arXiv:2609.18207}
}

@inproceedings{hirose2026asyncvla,
  author    = {Noriaki Hirose and Catherine Glossop and Dhruv Shah and Sergey Levine},
  title     = {{AsyncVLA}: An asynchronous {VLA} for fast and robust navigation on the edge},
  booktitle = {Proc. CoRL},
  year      = {2026}
}

@article{yates2021aoi,
  author  = {Roy D. Yates and Yin Sun and D. Richard {Brown III} and Sanjit K. Kaul and Eytan Modiano and Sennur Ulukus},
  title   = {Age of information: An introduction and survey},
  journal = {IEEE J. Sel. Areas Commun.},
  volume  = {39},
  number  = {5},
  pages   = {1183--1210},
  month   = may,
  year    = {2021}
}

@inproceedings{alves2017rtt,
  author    = {Daniel S. F. Alves and Katia Obraczka},
  title     = {An empirical characterization of {Internet} round-trip times},
  booktitle = {Proc. Q2SWinet},
  year      = {2017},
  pages     = {23--30}
}

@article{matsubara2023split,
  author  = {Yoshitomo Matsubara and Marco Levorato and Francesco Restuccia},
  title   = {Split computing and early exiting for deep learning applications: Survey and research challenges},
  journal = {ACM Comput. Surv.},
  volume  = {55},
  number  = {5},
  pages   = {90:1--90:30},
  year    = {2023}
}

@inproceedings{majima2026splitvla,
  author    = {Takumi Majima and Takayuki Nishio},
  title     = {Loss-robust split {VLA} inference framework toward real-time cloud-controlled robots: Proof of concept},
  booktitle = {Proc. IEEE INFOCOM (Poster)},
  year      = {2026}
}

\end{document}